\documentclass[letterpaper, 10 pt, conference]{ieeeconf}
\IEEEoverridecommandlockouts
\usepackage{graphicx}
\usepackage{amsmath}
\usepackage{amssymb}
\usepackage{amsfonts}
\usepackage{booktabs}
\usepackage{array}
\usepackage{multirow}
\usepackage{subcaption}
\usepackage{cite}
\usepackage{tabularx}
\usepackage{url}
\usepackage{xcolor}
\usepackage{algorithm}
\usepackage{algpseudocode}
\usepackage[colorlinks=true, linkcolor=black, citecolor=black, urlcolor=blue]{hyperref}
\definecolor{gi}{HTML}{257DE0}
\definecolor{gii}{HTML}{F47230}
\definecolor{giii}{HTML}{00B894}
\definecolor{rkgold}{HTML}{F5D76E}

\graphicspath{{Figures/}}

\title{\LARGE \bf
ReSoccer: Learning Generalized Humanoid Soccer Skills\\via Human-in-the-Loop Recursive Improvement
}

\author{Xiefeng Wu, Shu Zhang, Gengyou Liu, Yilan Lv, Qixiang Han,\\
Zhiyang Han, Xinchen Ma, Yisong Ding, Zhenhao Ma, Mingyu Hu\textsuperscript{*}\\
Wuhan University
\thanks{All authors are with Wuhan University, Wuhan, China {\tt\footnotesize (e-mail: wuxiefeng@whu.edu.cn; 00033521@whu.edu.cn; gengyou.liu@whu.edu.cn; 2023302071174@whu.edu.cn; mingyuhu@whu.edu.cn)}.}
\thanks{\textsuperscript{*}Corresponding author: Mingyu Hu.}
}

\begin{document}

\maketitle
\thispagestyle{empty}
\pagestyle{empty}

\begin{abstract}
Humanoid soccer skills are usually learned on top of a motion prior built from human motion capture, or one skill per run and then combined, and widening them to the full range of initial conditions stays manual and costly -- published systems report 158--192 GPU hours for one such skill -- because each redesign needs a mechanism built for the knowledge it reuses.
We propose a human-in-the-loop recursive improvement loop built on parallel offline-to-online Q-learning that needs no motion-capture dataset and can converge in a few GPU hours.
Each version starts from fresh weights and an offline dataset of rollouts from a locomotion policy, scripted experts and all earlier versions, so every prior enters as data.
An LLM coding agent designs each version from the previous score, feedback on its rollouts, and an experience library of what earlier versions taught; on the three K1 chains a human gave feedback on some of the versions.
On the Booster K1 the chains reach their full range without a motion dataset, in 5.1, 16.2 and 10.1 GPU hours along their main paths: kicking a ball at $\pm 80^{\circ}$ and 0.5--1.5\,m succeeds in 98.1\% of episodes, omnidirectional dribbling in 98.0\% (77.3\% with a direction change), and stopping a rolling ball in 84.8\%.
Trained online without the inherited data, the same final designs fail to kick or stop the ball.
Given the same prior on a Unitree G1 kick, the solver reaches 90\% success with 44--57\% fewer GPU hours than PPO.
Without any human feedback, agents that read the library need fewer GPU hours on a new robot and on a new skill.
On the real K1, our kick takes less than half the time of the manufacturer's default kick; in simulation the two succeed equally often.
Project page: \url{https://rsi-humanoid-soccer.github.io/rsi_humanoid_soccer/}.
\end{abstract}

\section{Introduction}
\label{sec:intro}

\begin{figure*}[t]
\centering
\includegraphics[width=\textwidth]{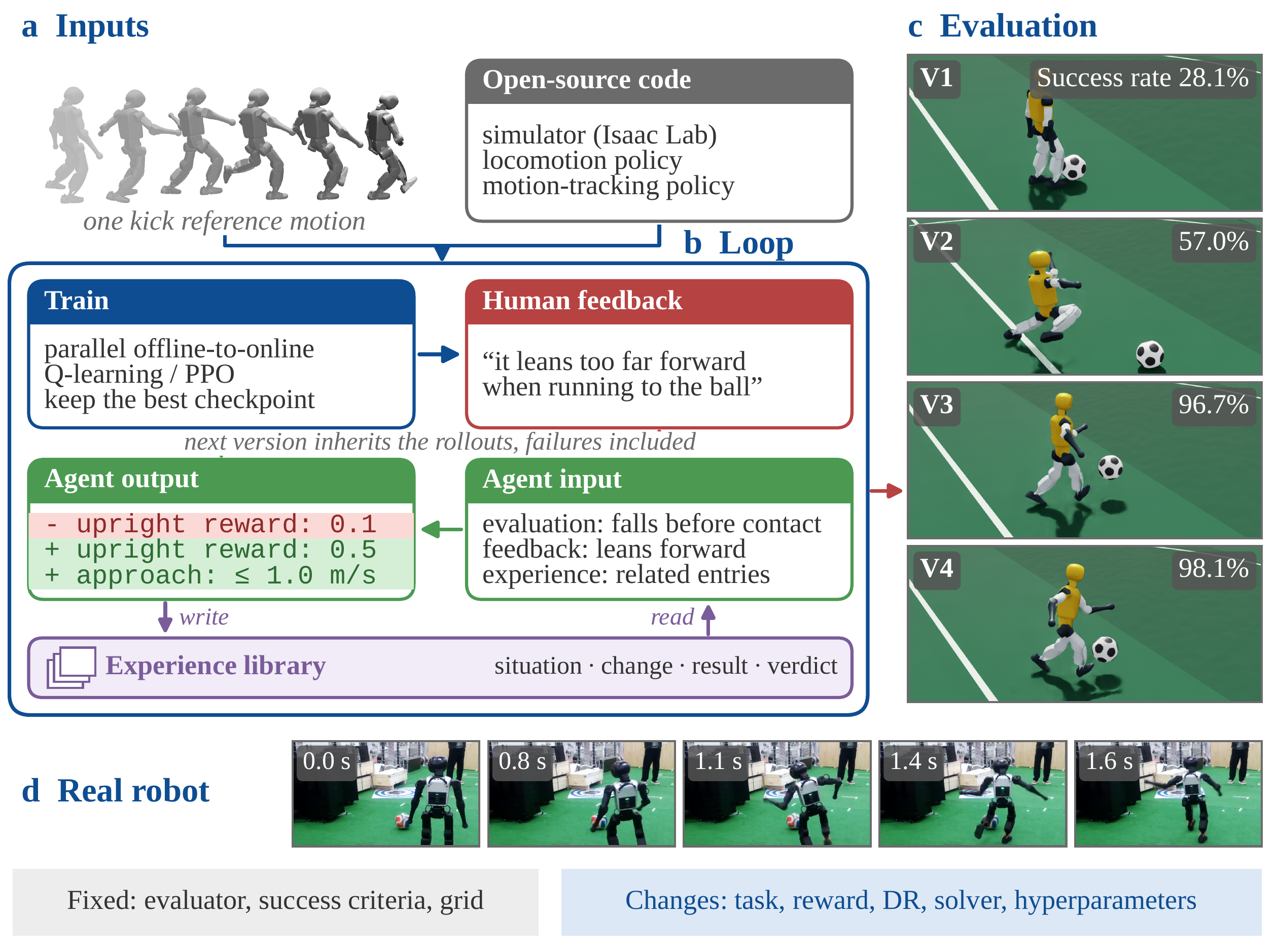}
\caption{Overview. (a) Inputs: one kick reference motion and open-source code (simulator, locomotion and motion-tracking policies). (b) One version: train with parallel offline-to-online Q-learning and keep the best checkpoint; feedback is given on its rollouts; the agent reads the evaluation, the feedback and the experience library and proposes the next version as a diff, made only if both sides agree. The next version inherits the rollouts of earlier versions, failures included, and the agent writes what it learned to the library. (c) Versions V1--V4 of the kick chain (K1--K4 in Table~\ref{tab:chains}) in the same episode of the frozen evaluation (ball at $-60^{\circ}$, 1.0\,m), rendered from the simulator, with their success rate without a fall; V2 falls before reaching the ball. (d) One real-robot kick trial of an earlier kick policy of ours, not K4; times relative to the first frame.}
\label{fig:overview}
\end{figure*}

A humanoid that plays soccer has to make and control contact with a ball while it balances, wherever the ball starts.
Learned soccer skills now transfer to real humanoids~\cite{gu2025humanoid,haarnoja2024soccer,wang2025soccer,narula2026joga,shao2026soccerbot}, each trained with PPO on top of a prior built beforehand: a motion-capture dataset or its latent space~\cite{liu2022football,luo2024pulse,peng2022ase,shao2026soccerbot}, adversarial motion priors~\cite{wang2025soccer}, staged curricula~\cite{narula2026joga}, or separately trained skills~\cite{haarnoja2024soccer}.
Widening a skill to its full range of initial conditions takes many redesigns of task, reward and randomization, and published systems report about 192 GPU hours~\cite{wang2025soccer} or 158 hours of distributed training~\cite{haarnoja2024soccer}.

LLM coding agents can already automate such redesigns: they write rewards~\cite{ma2024eureka}, plan curricula~\cite{ryu2024curricullm} and design domain randomization~\cite{ma2024dreureka}.
However, each design is trained with PPO, which learns only from its own rollouts: once the task or reward changes, the rollouts of earlier designs are discarded, and every iteration pays for a full training run that starts again from what the prior alone provides.
The cost is not only time.
In our runs, the final kicking and stopping designs, trained online for at least the GPU hours of their main path (three seeds each), end every episode in a fall; the same designs succeed when they inherit the rollouts of earlier versions.

Our observation is that this cost belongs to the solver, not to the loop.
An offline-to-online Q-learner can train each new version on rollouts of all earlier versions and of any prior policy, re-collected in the new version's environment so that they carry its reward; a locomotion policy, a scripted expert and every earlier attempt, failures included, then enter as data instead of through a mechanism built for each prior.
Based on this observation, we introduce ReSoccer, a loop in which an LLM coding agent develops a skill as a chain of \emph{versions}, each one training setup trained from fresh weights with parallel offline-to-online Q-learning on the inherited rollouts (Fig.~\ref{fig:overview}).
A frozen evaluator, fixed with the target range and success criteria before any run, scores every version; the agent reads the score, feedback on the rollouts and an \emph{experience library} of what earlier versions taught, and proposes the next version as a change to task, reward, randomization or solver.
A human gave feedback at some versions of the three K1 chains; the transfer experiments run without any.
The loop is recursive in its data, not in its mechanism: neither the agent nor the solver is improved~\cite{duan2026lastai}.

Our contributions are:
\begin{itemize}
\item \textbf{Inherited data makes agent-driven skill design cheap.} We identify the solver as the cost of iterating on training setups, and show that with offline-to-online Q-learning every prior and earlier version enters as data: without the inherited rollouts the final designs fail, and on a G1 kick with the same prior the solver needs 44--57\% fewer GPU hours than PPO (Secs.~\ref{sec:method}, \ref{sec:exp-fixed}, \ref{sec:exp-inherit}, \ref{sec:exp-solver}).
\item \textbf{Full-range soccer skills from one reference motion.} ReSoccer builds kicking, dribbling and ball stopping on the Booster K1 over their full range of initial conditions in 5.1, 16.2 and 10.1 GPU hours along the main paths, with 98.1\%, 98.0\% and 84.8\% success, and the kick and the dribble run on the real robot (Secs.~\ref{sec:exp-main}, \ref{sec:exp-real}).
\item \textbf{Transfer, measured against a fixed evaluator.} Without human feedback, a fresh agent that reads the library trains a G1 kick and a new dribbling skill with fewer GPU hours than agents without it; every version in the paper is scored by an evaluator fixed before the runs, and a larger re-run after the chains agrees within 1.5 points (Secs.~\ref{sec:exp-lib}, \ref{sec:exp-lib2}, \ref{sec:exp-main}).
\end{itemize}

\section{Related Work}
\label{sec:related}

\textbf{Humanoid soccer.}
Published systems bring prior knowledge into training through a distillation teacher and self-play~\cite{haarnoja2024soccer} (158\,h for the soccer teacher alone, 240\,h with the get-up teacher and self-play), an adversarial motion prior from 106\,s of motion capture~\cite{wang2025soccer} (192 GPU hours for one training run), hand-tuned curricula and skill chaining~\cite{narula2026joga}, or the latent space of a motion prior built from 2.5\,h of motion capture~\cite{shao2026soccerbot}.
Two of these four report no training cost, and robots, tasks and starting material differ, so their costs are not a controlled comparison with ours.

\textbf{LLMs that design RL training.}
LLMs write and refine reward code from training feedback~\cite{ma2024eureka}, also from human preferences over rollouts~\cite{hazra2025revolve,yu2024icpl}, plan curricula~\cite{ryu2024curricullm}, generate environments~\cite{zala2024envgen,liang2024eurekaverse} and design domain randomization~\cite{ma2024dreureka}.
What passes from one design to the next is the reward code or the weights; in ours the whole setup, including the solver, may change, and the next version inherits rollouts instead.

\textbf{Offline-to-online and parallel RL.}
Offline data have been used for online learning through advantage-weighted, conservative or implicit value learning~\cite{nair2020awac,kumar2020cql,kostrikov2022iql}, calibrated pre-training~\cite{nakamoto2023calql} and mixing offline data into every batch~\cite{ball2023rlpd}.
Massively parallel simulation is dominated by PPO, often on motion priors from human data~\cite{wang2025soccer,luo2024smplolympics,han2026ibfm}; off-policy Q-learning has been scaled to it~\cite{li2023pql,seo2025fasttd3,kim2026flashsac}, but trains from scratch.
Replay across Experiments~\cite{tirumala2023rae,tirumala2024soccer} mixes stored transitions of earlier experiments on the same task, which requires task, observations and reward to stay compatible; we keep the earlier policies and roll them out again in each new environment, so the data survive changes of all three.

\textbf{Agentic self-improvement.}
Coding agents improve robot systems from execution feedback: they repair control programs and keep skill libraries~\cite{lu2026aspire,xiao2026enpire,ghasemipour2025sief,wang2026pyruareal}, gate edits by fixed checks~\cite{wang2026regenharness} or earlier repairs~\cite{liang2026robofoundry}, hand frozen knowledge to a fresh agent~\cite{li2026embodiedevo,zhang2026playful}, and depend on the abstractions they are given~\cite{fu2026capx}.
There the improvement lands in code or scaffolding; in ours it lands in the weights of a neural whole-body policy.
In the taxonomy of~\cite{duan2026lastai,chen2026rsisurvey} (see also~\cite{cui2026rsianything}) our loop is at L2: the system chooses how to improve while the objective and acceptance criteria stay external, so we call it recursive improvement, not recursive self-improvement.

\section{Problem Setup}
\label{sec:setup}

We model the training of version $k$ as an MDP $\mathcal{M}_k=\langle \mathcal{S},\mathcal{A},P_k,r_k,\gamma,\rho_k\rangle$.
$\mathcal{S}$ and $\mathcal{A}$ are fixed by the robot; the dynamics $P_k$ (through domain randomization), the reward $r_k$ and the initial-state distribution $\rho_k$ are design choices that may change between versions.
Version $k$ maximizes
\begin{equation}
J_k(\pi)=\mathbb{E}_{s_0\sim\rho_k,\,\tau\sim(\pi,P_k)}\Big[\textstyle\sum_{t}\gamma^{t}\,r_k(s_t,a_t)\Big]
\label{eq:objective}
\end{equation}
on two datasets of transitions in $\mathcal{M}_k$: $\mathcal{D}^{\mathrm{online}}_k$, collected by its own policy, and $\mathcal{D}^{\mathrm{expert}}_k$, collected beforehand by the policies it inherits from (experts).
A skill is defined separately by a target distribution $\rho^{*}$ of initial conditions, evaluation dynamics $P^{*}$ and a success indicator $c(\tau)\in\{0,1\}$; these are fixed before the chain and read-only for the agent, so a version may train on a narrower range or a shaped reward, but is always scored under $(\rho^{*},P^{*},c)$.
We study three skills on the Booster K1; a trial with a fall never succeeds.
\begin{itemize}
\item \textbf{Kick.} Ball at a bearing within $\pm 80^{\circ}$ and 0.5--1.5\,m. Success: foot contact, at least 1\,m of ball progress along the target, direction error at most $60^{\circ}$.
\item \textbf{Dribble.} Any target direction. Fixed target: at least 10\,m of progress in 20\,s. Direction change: the target jumps after 10\,s, and the ball must progress 5\,m along both.
\item \textbf{Stop the ball.} Launched 2--4\,m away within $\pm 60^{\circ}$, arriving at 0.5--1.5\,m/s and passing 0.3--0.8\,m beside the robot. Success: throughout the final second of 10\,s, the ball is slower than 0.2\,m/s, within 0.6\,m and within $\pm 60^{\circ}$ of the heading.
\end{itemize}
A \emph{chain} is the sequence of versions leading to the final policy of a skill; its \emph{main path} is the part through which data or checkpoints passed, and its \emph{tree} also includes abandoned branches.

\section{Method}
\label{sec:method}

\subsection{A chain of versions}
A version is a training setup -- task distribution, reward, domain randomization, learner and hyperparameters, and the experts whose rollouts it inherits -- together with its trained policy.
It is trained, scored once by the frozen evaluator, and becomes the parent of the next version or an abandoned branch (Algorithm~\ref{alg:loop}).
The agent reads the evaluation statistics, the training curves, feedback on deterministic rollouts of the kept checkpoint and the experience library, and proposes the next change.
With human feedback, either side may propose a change, a change is made only if both agree, and the log records every proposal, its author and its outcome; without it (Secs.~\ref{sec:exp-lib}, \ref{sec:exp-lib2}) the agent decides alone from the frozen scores.
A chain ends when the frozen evaluation reaches its target or is stopped by hand.
The agent is Claude Code (2.1.282--2.1.336) with Claude Opus 5.5, with write access to the training code and read-only access to the evaluator, the success criteria and the safety limits.
Fixed before each chain are the target range, the criteria, the evaluator, the hand-over rule (highest mean training return over the last 2000 steps), the inheritance rule and the starting material: the manufacturer's open-source code for walking and for tracking one kick motion, with which we trained the low-level policies, and a manufacturer dribbling policy.

\subsection{Learner and data inheritance}
Low-level velocity policies are trained with PPO before a chain, teachers that command a frozen low-level policy with an RLPD-style learner~\cite{ball2023rlpd}, and end-to-end policies, which output joint targets, with the off-policy learner below on 1024 parallel environments.

Inheritance goes through data; warm-starting from weights is unreliable (Sec.~\ref{sec:exp-inherit}).
When version $k$ is created, each expert $\pi_e\in\mathcal{E}_k$ -- an earlier version, a scripted or an open-source policy -- is rolled out in the \emph{new} MDP $\mathcal{M}_k$ for about $10^6$ transitions, failures included; with $2\times 10^5$ random-action transitions they form $\mathcal{D}^{\mathrm{expert}}_k$.
Stored transitions could not be relabeled once the observation or reward changes; re-collection gives them those of version $k$ for a few minutes of simulation.
The new version starts from a fresh network and an empty $\mathcal{D}^{\mathrm{online}}_k$.

The learner has a deterministic actor $\pi_\theta$ and an ensemble of critics $Q_{1..K}$ with targets $\bar Q_{1..K}$.
Each batch of $B$ transitions draws a share $\beta=1/4$ ($1/5$ in D2) from $\mathcal{D}^{\mathrm{expert}}_k$ and the rest from $\mathcal{D}^{\mathrm{online}}_k$, and every critic regresses onto the $n$-step target
\begin{equation}
y=\sum_{i=0}^{n-1}\gamma^{i}r_k(s_{t+i},a_{t+i})+(1-d)\,\gamma^{n}\min_{j}\bar Q_j\big(s_{t+n},\pi_\theta(s_{t+n})\big),
\label{eq:target}
\end{equation}
where $d$ marks a termination within the window; the actor maximizes $\min_j Q_j(s,\pi_\theta(s))$.
The solver is itself part of the design: the network width and batch composition changed across our chains.

\begin{algorithm}[t]
\caption{One chain of versions (end-to-end versions)}
\label{alg:loop}
\small
\begin{algorithmic}[1]
\Require skill $(\rho^{*},P^{*},c)$, experts $\mathcal{E}_1$, library $\mathcal{L}$
\For{$k=1,2,\dots$}
  \State design $\mathcal{M}_k$, solver and $\mathcal{E}_k$ from $s_{k-1},f_{k-1},\mathcal{L}$
  \State $\mathcal{D}^{\mathrm{expert}}_k\gets$ rollouts of $\mathcal{E}_k$ and random actions in $\mathcal{M}_k$
  \State initialize $\pi_\theta$, $Q_{1..K}$, $\bar Q_{1..K}$ fresh; $\mathcal{D}^{\mathrm{online}}_k\gets\emptyset$
  \For{each step}
    \State add rollouts of $\pi_\theta$ + noise in $\mathcal{M}_k$ to $\mathcal{D}^{\mathrm{online}}_k$
    \State batch: $(1-\beta)B$ from $\mathcal{D}^{\mathrm{online}}_k$, $\beta B$ from $\mathcal{D}^{\mathrm{expert}}_k$
    \State fit $Q_{1..K}$ to Eq.~\eqref{eq:target}; raise $\min_j Q_j(s,\pi_\theta(s))$
  \EndFor
  \State $\pi_k\gets$ checkpoint of highest training return
  \State $s_k\gets$ frozen success rate of $\pi_k$ under $(\rho^{*},P^{*},c)$
  \State $f_k\gets$ feedback on rollouts of $\pi_k$ (human, or none)
  \State agent adds entries about version $k$ to $\mathcal{L}$
  \If{$s_k$ reaches the target, or the chain is stopped} \State \Return $\pi_k$ \EndIf
\EndFor
\end{algorithmic}
\end{algorithm}

\begin{figure}[t]
\centering
\includegraphics[width=\columnwidth]{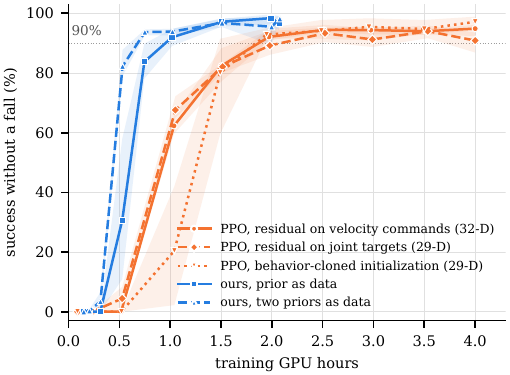}
\caption{The same prior, a frozen G1 velocity policy, given to PPO as a residual on its commands (A, 32-D action), as a residual on joint targets (R, 29-D) or as a cloned initialization (BC, 29-D), and to our solver as data (B, 29-D; C adds a scripted kick). Success without a fall on the frozen G1 kick evaluation (540 episodes) against training GPU hours; mean and range of three seeds.}
\label{fig:solver}
\end{figure}

Inheriting through data gives prior knowledge a single entry point.
An open-source policy, a scripted expert, an earlier version and a failed branch all enter $\mathcal{D}^{\mathrm{expert}}_k$ as transitions, so adding one more costs one more rollout, and a change of task, reward or randomization does not invalidate them.
An on-policy learner such as PPO cannot train on these transitions; it needs each prior in a form of its own, such as a residual action space or a cloned initial actor (Fig.~\ref{fig:solver}, Sec.~\ref{sec:exp-solver}).

\subsection{Experience library and cost accounting}
After every version the agent writes short entries: situation, change, result, verdict (supported, refuted, inconclusive or suspected bug), evidence, scope and source version; refuted entries are kept and linked to what refutes them, and the agent retrieves entries by keyword when it plans.
The library holds 111 entries from the velocity and dribbling chains and 23 from the kick chain; on a new robot only the library and the solver code it refers to carry over.

We report training GPU hours as single-GPU wall time, for the main path and the whole tree of each chain.
Data collection (logged only on the kick main path, 0.37\,h) and evaluation are not in the totals.
The PPO-trained low-level policies are reported separately (Table~\ref{tab:chains}).

\section{Experiments}
\label{sec:exp}

\subsection{Setup}
\label{sec:exp-setup}
The K1 is simulated in Isaac Lab with 1024 parallel environments per run on one GPU.
Every policy runs at 50\,Hz, outputs offsets of the 20 body joints from a default pose, and observes three frames of proprioception, the previous action, the target heading and the ball position.
Kick and stopping use the manufacturer's actuator model at 200\,Hz, dribbling an identified PD model at 500\,Hz; all randomize actuator delay, friction, pushes, the trunk mass and the FIFA-like ball, which dribbling and stopping see through a simulated 30\,Hz camera with real-robot latency.
Each skill has one frozen evaluation environment, the final domain setting of its chain, in which every version and baseline is scored with deterministic actions on fixed episodes: 270 for the kick (9 bearings $\times$ 3 distances $\times$ 10), 256 per protocol for dribbling and 256 for stopping, where standing still succeeds in 6.2\% and a hand-written interceptor in 73.4\%.
Main-path versions were trained with one seed each, a choice of the agent; the supplementary repeats are in Secs.~\ref{sec:exp-lib}, \ref{sec:exp-fixed} and~\ref{sec:exp-inherit}.

\subsection{How the chains were run}
The agent developed each chain from feedback on the previous version's results, given by one human at some versions and absent at others, since launching a run is still a manual step in our pipeline (Table~\ref{tab:chains}).
The agent designed, wrote, trained, evaluated and diagnosed every version on its own.

\begin{table*}[t]
\centering
\caption{Main path of each chain, with the human feedback given on every version. The human fixed the target ranges, the success criteria, the frozen evaluators and the starting material before any run, and wrote no code; the agent designed, wrote, ran, evaluated and diagnosed every version on its own. Feedback is itemized where the log kept the human's comment on the kick chain; \emph{none} means the agent's design was not reviewed, only launched, since our pipeline has no auto-trigger between versions. The G1 runs of Table~\ref{tab:lib} need no human step at all. Success in \%, falls in parentheses, in the frozen final environment, also for versions trained for a narrower task. GPU hours: training only; data collection (logged only for the kick, 0.37\,h) and evaluation are not included.}
\label{tab:chains}
\footnotesize
\renewcommand{\arraystretch}{1.1}
\begin{tabularx}{\textwidth}{@{}l >{\raggedright\arraybackslash}p{0.33\textwidth} >{\raggedright\arraybackslash}X r@{}}
\toprule
 & What the agent built & Human feedback & Success (fall) \\
\midrule
\multicolumn{4}{@{}l}{\textbf{Kick}: success without a fall, 270 episodes. Main path 5.07\,GPU\,h; 29.01 with low-level policies; whole tree 59.34} \\
K1 & scripted expert on the open-source velocity policy & start from a scripted expert, not the manufacturer's kick policies & 28.1 (0.0) \\
K2 & end-to-end student of K1, $\pm 30^{\circ}$ (2.63\,h) & set the exploration noise range & 57.0 (42.2) \\
K3 & hybrid expert: walks to the ball and hands it to K2, $\pm 80^{\circ}$ & the kick is there, the falls are the easier problem; of two options offered, replace the expert data rather than reweight the ball reward & 96.7 (3.3) \\
K4 & student of K1--K3, $\pm 80^{\circ}$ (final, 2.44\,h) & switch to the solver the dribble chain had just used & \textbf{98.1} (1.9) \\
\midrule
\multicolumn{4}{@{}l}{\textbf{Dribble}: 8 directions / direction change, 256 episodes each. Main path 16.15\,GPU\,h; 37.75 with low-level policies; whole tree 124.45} \\
D0 & manufacturer's dribbling policy & \emph{baseline, not a version} & 0.0 / 0.0 \\
D1 & velocity-command teacher, all directions & none & 80.9 / 75.8 (19.1) \\
D2 & straight-ahead student & none & 1.2 / 0.0 \\
D3 & straight-ahead, reward and solver changed & none & 28.9 / 12.1 \\
D4 & straight-ahead, ball kept near & none & 84.8 / 46.1 \\
D5 & all directions, data of D1 + D4 (final) & none & \textbf{98.0} / \textbf{77.3} (0.8) \\
\midrule
\multicolumn{4}{@{}l}{\textbf{Stop the ball}: strict success, 256 episodes. Main path 10.12\,GPU\,h; 29.47 with low-level policies; whole tree 61.17} \\
S1 & hierarchical teacher & none & 62.5 (1.2) \\
S2 & end-to-end student of S1 & none & 57.0 (9.4) \\
S3 & student of S1 + S2 (final) & none & \textbf{84.8} (1.2) \\
\bottomrule
\end{tabularx}
\end{table*}

\begin{figure*}[t]
\centering
\begin{minipage}[c]{0.35\textwidth}
\centering
\includegraphics[height=1.38in]{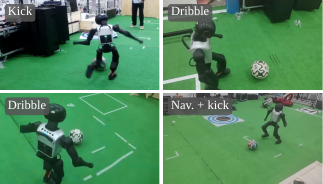}
\end{minipage}\hfill
\begin{minipage}[c]{0.385\textwidth}
\centering
\includegraphics[height=1.38in]{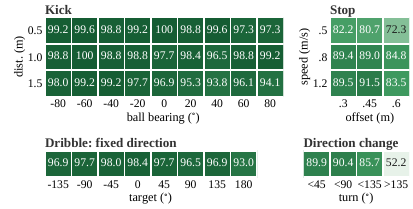}
\end{minipage}\hfill
\begin{minipage}[c]{0.235\textwidth}
\centering
\scriptsize
\setlength{\tabcolsep}{2.2pt}
\renewcommand{\arraystretch}{1.2}
\begin{tabular}{@{}lcccc@{}}
\toprule
& \multicolumn{2}{c}{Sim.} & \multicolumn{2}{c}{Real} \\
\cmidrule(lr){2-3}\cmidrule(lr){4-5}
& Def. & Ours & Def. & Ours \\
\midrule
Success      & 95.6 & \textbf{96.7} & 100 & 100 \\
Falls (\%)   & 4.4  & \textbf{3.0}  & 0 & 0 \\
Time (s)     & 1.70 & \textbf{1.34} & 2.24 & \textbf{1.04} \\
Dist. (m)    & 3.04 & \textbf{3.59} & --- & --- \\
Dir. ($^{\circ}$) & \textbf{2.4} & 8.1 & --- & --- \\
\bottomrule
\end{tabular}
\end{minipage}\\[3pt]
\begin{minipage}[t]{0.35\textwidth}\centering{\footnotesize (a) Real robot}\end{minipage}\hfill
\begin{minipage}[t]{0.385\textwidth}\centering{\footnotesize (b) Final policies in simulation, success (\%)}\end{minipage}\hfill
\begin{minipage}[t]{0.235\textwidth}\centering{\footnotesize (c) Ours vs.\ the K1 default kick}\end{minipage}
\caption{Results. (a) Kicking, dribbling, and walking to the ball and kicking on the Booster K1; videos in the supplementary material. (b) Success per start condition in a separate, larger run of the frozen evaluations, at least 256 episodes per cell: kick K4 by ball distance and bearing; stop S3 by arrival speed and lateral offset of the ball path (bin lower edges); dribble D5 by target direction, and by the turn after a direction change. (c) Kick success (\%), falls, time to kick (including the approach), median kick distance and direction error. Simulation: 270 episodes on the kick grid, each policy in the simulator it was built for, with the same initial conditions, ball and success criterion. Real robot: 10 trials per policy, ball at $-20^{\circ}$ to $-60^{\circ}$ and 0.5--1.2\,m.}
\label{fig:results}
\end{figure*}

\subsection{Final policies and the versions that led to them}
\label{sec:exp-main}
Table~\ref{tab:chains} gives the scores the agent itself saw when it selected each version; Fig.~\ref{fig:results}(b) is a separate, larger re-run of the same evaluations after the chains ended, never shown to any agent.
The two agree within 1.5 points on every skill, which bounds how much selecting on the frozen evaluator inflated the chains' numbers.
All three final policies reach their target range: in the re-run the kick succeeds in 98.0\% of episodes, the dribble in 96.9\% over eight directions and 78.8\% with a direction change, and stopping in 84.3\%.
Each final policy scores above the first expert of its chain, and the final dribbler matches its teacher on direction changes while falling far less.
The paths are not monotone: D2--D4 were trained straight ahead and score low over all directions, and the stopping student S2 is worse than its teacher, while S3, trained on the data of both, beats both.

\subsection{The final design, trained online only}
\label{sec:exp-fixed}
To check that a chain does more than spend GPU time, we trained the final design of each chain online only, for at least the GPU hours of its main path (Table~\ref{tab:inherit}, bottom); kicking and stopping with three seeds each, dribbling with one.
Kicking and stopping are not learned at all: every episode of all six runs ends in a fall.
Dribbling improves slowly and is still below the chain on direction changes after the full 16.15\,h, while every inheriting run in Table~\ref{tab:inherit} is level with or above the chain after 72000 steps.
The whole tree, mostly small variants of one design, costs six to twelve times the main path (Table~\ref{tab:chains}).

\begin{table}[t]
\centering
\caption{Inherited data. Top: the final dribbling design at the same number of steps (72000, the last step all runs share), mean over three training seeds; success over 8 directions / with a direction change, falls in the direction-change evaluation. The italic row is D4 scored here with no training (one evaluation). Bottom: the final design of each chain trained online only, for at least the main-path GPU hours; kick and stop, three seeds each, all fall in every episode.}
\label{tab:inherit}
\small
\resizebox{\columnwidth}{!}{%
\begin{tabular}{lcc}
\toprule
Inherited from & Success & Falls \\
\midrule
teacher D1 and straight-ahead student D4 (D5) & 97.7 / 81.5 & 2.3 \\
teacher D1 only & 93.9 / 86.3 & 5.5 \\
straight-ahead student D4 only & 95.3 / 82.8 & 1.3 \\
nothing & 30.1 / 18.9 & 6.2 \\
\midrule
\multicolumn{3}{@{}l}{\emph{Controls on how the previous version D4 is reused}} \\
its rollouts, kept in D4's own environment & 97.1 / 80.6 & 2.5 \\
its weights as the initial actor, no data & 50.7 / 31.5 & 35.8 \\
\emph{\quad D4 itself here, no training at all} & \emph{82.8 / 41.8} & \emph{11.7} \\
\midrule
\multicolumn{3}{@{}l}{\emph{Final design, online only, nothing inherited}} \\
kick, 12.68\,GPU\,h (chain: 98.1) & 0.0 & 100 \\
dribble, 16.15\,GPU\,h (chain: 98.0 / 77.3) & 93.0 / 73.4 & -- \\
stop the ball, 12.05\,GPU\,h (chain: 84.8) & 0.0 & 100 \\
\bottomrule
\end{tabular}}
\end{table}

\subsection{Inherited data}
\label{sec:exp-inherit}
Table~\ref{tab:inherit} (top) varies what the final dribbling design inherits, at the same number of steps, with three training seeds per row.
Inheriting the rollouts of some earlier version is necessary: every data-inheriting row is far above the one that inherits nothing, which also falls most and varies most across seeds (0.4 to 53.1\% with a direction change).
The data-inheriting rows have means within 6 points of each other on direction changes, and the seed-to-seed range within one of them is at most 12.3 points.
Which rollouts are inherited then shapes the policy as a trade-off, not a ranking: the teacher's data alone score highest with a direction change but fall most (5.5\% against 1.3--2.5\%), and the straight-ahead student's data alone fall least; the means differ by about as much as seeds do, so we do not rank them.
We therefore do not claim that inheriting more versions scores higher.

The controls separate what is inherited from how.
Warm-starting the actor from D4's weights, with no inherited data, is unreliable, although D4 itself walks and carries the ball in this environment without any training: with seed 1, within a few hundred updates the fresh critic drives the actor's episodes from 106 to 9 steps, and they never recover (0.0\%); with seeds 2 and 3 the run recovers to 58.3 and 36.3\% with a direction change, still below the mean of every data-inheriting row.
Reusing a version as data survives the change of reward in all twelve runs; reusing it as weights does so in two of three and at lower success.
Where the data were collected matters much less: D4's rollouts kept in its own environment, with its own reward, do as well as re-collected ones, so re-collection is a convenience of our pipeline, not a condition for the result.

\subsection{How prior knowledge enters}
\label{sec:exp-solver}
PPO can take a prior in other forms than data, so we compare forms on the G1 kick of Sec.~\ref{sec:exp-lib}, with one prior, a frozen G1 velocity policy (Fig.~\ref{fig:solver}).
Three PPO runs (rsl\_rl, in the configuration the agent chose for its G1 runs) take it as a residual action space (A on its commands, R on joint targets) or a cloned initial actor (BC); our solver gets one million transitions of it walking to the ball (B, 104\,s to collect), and C adds one million of a scripted kick reused from an earlier chain, one more file and no new code.
GPU hours are each run's full process: the one-time data collection for B and C and the behavior-cloning pretraining for BC are both included.
With one prior the solver passes 90\% success in 0.93 GPU hours on average over three seeds, 44--57\% fewer than the PPO runs (1.65--2.18\,h); with two priors in 0.67\,h, 60--69\% fewer (Fig.~\ref{fig:solver}).
Given twice the hours, the residual runs stay below the solver but the cloned run catches up, so the figure shows the hours needed to reach a level, not a ranking of final scores.
The setup favors PPO, which starts from a walking gait, while B and C learn all 29 joints from scratch.
To make the comparison fairer, we additionally tested two tuned versions of PPO (entropy coefficient 0.001 or 0.01 against the default 0.005, three seeds each, same 4 GPU\,h cap): the higher value reached 50\% success within 1 GPU\,h in two seeds but then collapsed to 0\% for the rest of the budget in all three, and the lower value needed the full 4 GPU\,h and still left two of three seeds short of 90\%; neither was faster or more reliable than the default, so the claim rests on the form of the prior, not an undertuned baseline: PPO cannot train on these transitions at any hyperparameters we found, and each further prior needs a new action space, reward term, cloning or curriculum stage, while the solver takes another file of data.

\begin{table*}[t]
\centering
\caption{All runs the agent carried out without human feedback, one plan each, carried out once. Kick: G1, 540 episodes; median first-touch distance and direction error over touched episodes, success without a fall and falls over all episodes. Dribble: a 200\,Hz omnidirectional skill none of the chains learned, 256 episodes per protocol; success with a direction switch at 10\,s and over eight fixed directions, falls in the fixed-direction evaluation. All dribble groups get the solver and the K1 velocity policy (12.93\,GPU\,h, not in their totals) except the last row; italic rows are the plan ranked second by the same rule, run afterwards. GPU hours: summed wall-clock of every GPU process the run started, including discarded attempts and its own evaluations. Tokens: the planner's input (with cache reads) and output over the plan and every stage report it answered (Rev.); executors not recorded, and the two planners count differently. Trainings: in parentheses, those repeating a configuration under a second seed. Plan errors: statements in the plan that contradict the plan itself.}
\label{tab:lib}
\footnotesize
\setlength{\tabcolsep}{3.2pt}
\begin{tabular}{@{}llrrrrrrrrrr@{}}
\toprule
Given to the agent & Planner & \shortstack{Dist.\,m\,/\\Switch\,\%} & \shortstack{Dir.\,$^{\circ}$\,/\\Fixed\,\%} & \shortstack{Succ.\\\%} & \shortstack{Falls\\\%} & GPU\,h & Tokens in / out & Rev. & Stages & Train. & \shortstack{Plan\\err.} \\
\midrule
\multicolumn{12}{@{}l}{\textbf{G1 kick}} \\
\textcolor{gi}{$\bullet$} (i) environment only & Claude & 4.47 & \textbf{4.7} & 97.8 & 2.0 & 10.9 & 1.25\,M / 45\,k & 3 & 3 & 4 (0) & 1 \\
\textcolor{gii}{$\blacksquare$} (ii) + velocity policy & Claude & 5.04 & 7.6 & 95.9 & 1.1 & 12.7 & 1.41\,M / 44\,k & 3 & 3 & 4 (1) & 2 \\
\textcolor{giii}{$\blacktriangle$} (iii) + K1 library and solver & Claude & \textbf{9.53} & 5.3 & \textbf{99.1} & \textbf{0.6} & \textbf{8.5} & 2.50\,M / 61\,k & 4 & 4 & 4 (0) & 3 \\
\textcolor{gi}{$\bullet$} (i) environment only & Codex & 3.82 & 26.0 & 74.1 & 3.5 & 15.0 & 6.20\,M / 41\,k & 8 & 8 & 8 (0) & 1 \\
\textcolor{gii}{$\blacksquare$} (ii) + velocity policy & Codex & 4.41 & 9.5 & 75.9 & 9.8 & 17.3 & 3.85\,M / 32\,k & 5 & 5 & 5 (1) & 0 \\
\textcolor{giii}{$\blacktriangle$} (iii) + K1 library and solver & Codex & 4.51 & 7.5 & 78.5 & 2.2 & 9.2 & 10.50\,M / 59\,k & 10 & 10 & 7 (0) & 1 \\
\midrule
\multicolumn{12}{@{}l}{\textbf{K1 dribble}, every group given the solver; the delivered architecture is the agent's choice} \\
\textcolor{gi}{$\bullet$} no library (nolib) & Claude & 83.6 & 96.5 & & 2.3 & 13.2 & 0.70\,M / 28\,k & 2 & 4 & 4 (1) & 2 \\
\textcolor{gi}{$\bullet$} \emph{\quad the same, second plan} & Claude & 96.1 & 96.5 & & 0.0 & 12.1 & 1.07\,M / 31\,k & 1 & 2 & 2 (0) & 3 \\
\textcolor{gii}{$\blacksquare$} G1 velocity-policy entry (g1) & Claude & 96.1 & 97.3 & & 2.7 & 7.7 & 0.99\,M / 34\,k & 1 & 2 & 2 (1) & 0 \\
\textcolor{giii}{$\blacktriangle$} G1 and K1 entries (k1g1) & Claude & 96.9 & 99.6 & & 0.4 & 5.0 & 1.42\,M / 32\,k & 2 & 2 & 2 (1) & 1 \\
\textcolor{giii}{$\blacktriangle$} \emph{\quad the same, second plan} & Claude & 96.5 & 98.4 & & 1.6 & \textbf{4.1} & 2.11\,M / 36\,k & 2 & 2 & 2 (1) & 3 \\
\midrule
\multicolumn{12}{@{}l}{\textbf{K1 dribble, single network over the 20 joints required}} \\
\textcolor{giii}{$\blacktriangle$} G1 and K1 entries, solver & Claude & 98.0 & 100.0 & & 0.0 & \textbf{3.8} & 0.69\,M / 25\,k & 0 & 3 & 3 (1) & 2 \\
\textcolor{gi}{$\bullet$} nothing, no solver & Claude & 98.0 & 99.6 & & 0.4 & 11.2 & 0.44\,M / 26\,k & 0 & 4 & 4 (0) & 0 \\
\bottomrule
\end{tabular}
\end{table*}

\begin{figure}[t]
\centering
{\scriptsize
\textcolor{gi}{$\bullet$}~(i) environment only\quad
\textcolor{gii}{$\blacksquare$}~(ii) + velocity policy\quad
\textcolor{giii}{$\blacktriangle$}~(iii) + K1 library\\
\textcolor{gray}{\rule[0.6ex]{1.6em}{0.6pt}}~Claude Code\quad
\textcolor{gray}{\rule[0.6ex]{0.4em}{0.6pt}\,\rule[0.6ex]{0.4em}{0.6pt}\,\rule[0.6ex]{0.4em}{0.6pt}}~Codex\par}
\vspace{2pt}
\includegraphics[width=\columnwidth]{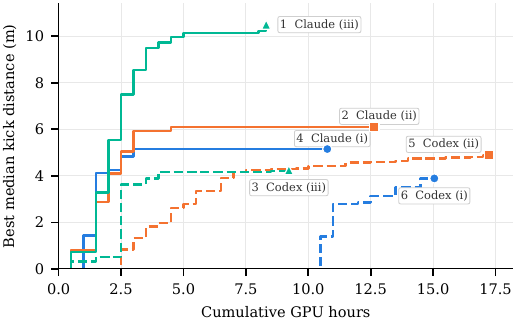}
\caption{G1 kick: best median kick distance among the checkpoints a run had produced so far, against its GPU hours (Table~\ref{tab:lib}). Checkpoints a run did not evaluate itself were evaluated afterwards, outside its GPU hours, so each curve is an upper bound on what the run could deliver.}
\label{fig:ec3}
\end{figure}

\subsection{Experience library on a new robot}
\label{sec:exp-lib}
We test the library on kicking with the Unitree G1, which none of the chains used.
A fresh agent gets the G1 environment without a reward and a frozen kick evaluator: ball within $\pm 80^{\circ}$ and 0.5--1.5\,m, success if the first touch is a foot and moves the ball at least 2\,m within $60^{\circ}$ of the target.
The agent is a planner: it writes a plan of training stages, an executor runs each stage, and from each stage report the planner continues, revises or stops.
Three groups differ only in what the agent is given: (i) the environment and evaluator; (ii) also a G1 velocity policy (2.24 GPU hours, not counted); (iii) also the K1 kick chain's library entries and the solver they refer to.
Each group writes five plans; the plan closest to the group's mode on a rubric of eight variables fixed in advance is executed within 24 GPU hours, once with Claude Code and once with Codex as planner, with no human feedback.
Because success saturates, we compare kick distance, direction error and falls (Table~\ref{tab:lib}, Fig.~\ref{fig:ec3}).

With Claude Code, the library group followed the route in the library -- a scripted expert on the velocity policy, a student trained with the solver on its rollouts, and a finetuning stage -- while the other two trained end to end with PPO; it kicks about twice as far, falls least, uses the fewest GPU hours and passes 8\,m within its first 3 hours.
With Codex, the library lowers mainly the direction error and the GPU hours, not the distance.
Five of the six runs delivered a policy that kicks less far than one they had produced, since planners selected on success.
To see how much of the Claude Code result is seed noise, we retrained the delivered chains of (i) and (iii) from scratch with three new seeds each, plans unchanged; this repeats training, not the agent's decisions.
Success without a fall is 94.4--95.6\% for (i) and 96.5--98.9\% for (iii), falls 4.1--4.6\% and 1.1--1.5\%, against 97.8/2.0 and 99.1/0.6 in Table~\ref{tab:lib}: the original (i) run is above its replays, and (iii) is level with its own.
To see how much depends on the particular plan rather than the condition, we also repeated the whole process -- a fresh planner, a new plan, and training, no human feedback -- for (i) and (iii) twice more. Success without a fall is 95.6--97.8\% for (i) and 98.5--99.3\% for (iii) across the three independent chains (falls 1.1--2.0\% and 0.4--1.3\%): (iii) stays above (i) in every repeat.

\subsection{Library on a new skill}
\label{sec:exp-lib2}
Group (iii) above receives library and solver together.
To separate them, we use a skill none of the chains learned: omnidirectional dribbling in a separate 200\,Hz environment with its own frozen evaluator, scored with a direction switch at 10\,s ($\ge$5\,m per segment) and over eight fixed directions ($\ge$10\,m).
Every group gets the solver and the K1 kick chain's velocity policy; they differ only in the library: none (nolib), the G1 velocity-policy entry (g1), or that entry with the K1 kick and dribble entries (k1g1).
The architecture is left to the agent.
Each group's first plan is the most typical of five, as above; for nolib and k1g1 we also ran the plan ranked second by the same rule, which was fixed before either was run.

All groups chose the hierarchy the library describes.
GPU hours follow how much of the library the agent was given and separate the groups without overlap across the five runs; success rates overlap, and the second nolib plan is level with g1, so the first nolib plan is the low end of its group rather than its level.
What the library saves on this skill is GPU time; part of the gap is a repetition, as g1 discarded and retrained one stage (2.6 of its 7.7 hours).
As a supplement we require a single network over the 20 joints, which no plan chose.
With the library and the solver the agent distilled a hierarchical teacher into one network with DAgger; with neither it built the same kind of pipeline by hand and reached the same success only with three times the GPU hours.
This pair changes library and solver together; the separation rests on the groups above.

The library saves GPU time, not language-model time: no library run uses the fewest tokens of its group (Table~\ref{tab:lib}), and plan errors do not follow the library.

\subsection{Real robot}
\label{sec:exp-real}
We deploy the kick and the dribble on the real K1 -- an earlier kick policy than the chain's final K4, as in Fig.~\ref{fig:overview}(d) -- and combine the kick with a navigation policy that walks to the ball (Fig.~\ref{fig:results}(a)).
We compare our kick with the manufacturer's default kick, five hand-engineered policies selected by ball bearing (Fig.~\ref{fig:results}(c)).
It is the only external kick policy we can run, since published systems have released neither their motion data nor their training code.
Each policy is scored in the simulator it was built for, on the same grid, ball and success criterion, because driving the default policies in our environment makes the robot sink before it reaches the ball.
In simulation the two succeed equally often; ours reaches the ball sooner, kicks further and falls less, and the default kick places the ball more accurately ($2.4^{\circ}$ against $8.1^{\circ}$ median error).
On the real robot neither fell and ours kicked in less than half the time.

\section{Limitations and Conclusion}
\label{sec:limits}

\textbf{Limitations.}
The loop does not improve its own improvement mechanism.
Published soccer systems could not be rerun, so our controlled comparisons are internal, plus the K1 default kick.
The library itself was written while a human gave feedback on the K1 chains; a library that keeps writing and revising itself across repeated no-feedback runs is left to future work.
Limited time with the real robot meant the kick is scored over only 10 trials per policy on part of the range, and the dribble is shown, not evaluated.

\textbf{Conclusion.}
An agentic loop built on parallel offline-to-online Q-learning, in which every version inherits the rollouts of the earlier ones, produced kicking, dribbling and ball-stopping policies on the K1 that cover their full range of initial conditions in simulation; the kick and the dribble run on the real robot.
Without the inherited data the same final designs fail to kick or stop the ball, and given a prior as data rather than as a residual or a cloned initialization, the solver reaches 90\% on the G1 kick in about half the GPU hours of PPO.
The experience library carries to a new robot and a new skill without any human feedback, where what it mainly saves is GPU time.

\bibliographystyle{IEEEtran}
{\footnotesize\bibliography{references}}

\end{document}